\documentclass[10pt,twocolumn,letterpaper]{article}

\usepackage[pagenumbers]{cvpr} 

\usepackage{amsmath}
\usepackage{amssymb}
\usepackage{booktabs}
\usepackage{xcolor}
\definecolor{markgreen}{RGB}{34,139,34}
\definecolor{markblue}{RGB}{31,119,180}
\definecolor{markred}{RGB}{214,39,40}
\providecommand{\cmark}{\textcolor{markgreen}{\checkmark}}
\providecommand{\xmark}{\textcolor{markred}{$\times$}}
\providecommand{\pmark}{\textcolor{markblue}{$\circ$}}

\definecolor{cvprblue}{rgb}{0.21,0.49,0.74}
\usepackage[pagebackref,breaklinks,colorlinks,allcolors=cvprblue]{hyperref}

\def\confName{CVPR}
\def\confYear{2027}

\title{3AGameFactory-GameBench: A Benchmark for Evaluating LLMs' Real-World Game Development Capabilities}

\newcommand{\GameBenchAuthorBlock}{%
\parbox{\textwidth}{\centering
\normalsize
Yifan Yang\textsuperscript{1*}, Bohan Zeng\textsuperscript{2*\ensuremath{\dagger}}, Kaixin Zhu\textsuperscript{3*}, Tianqi Xiao\textsuperscript{4*},
Yuanyi Yan\textsuperscript{5*}, Jinhang Liu\textsuperscript{2*}, Dongge Yu\textsuperscript{2*}, Zhou Liu\textsuperscript{2*}, 
Chengyu Shen\textsuperscript{2*}, Zeli Su\textsuperscript{2*}, Mingkun Chang\textsuperscript{6*},
Daili Hua\textsuperscript{2*}, Zihao Wu\textsuperscript{2*}, Yifan Dai\textsuperscript{7*}, Yuran Wang\textsuperscript{2*},
Chengzhuo Tong\textsuperscript{2*}, Hao Liang\textsuperscript{2}, Xiaochen Ma\textsuperscript{8},
Ruichuan An\textsuperscript{2}, Sheng Zhang\textsuperscript{2}, Zhen Hao Wong\textsuperscript{2}, Mingrui Chen\textsuperscript{9}, Yang Shi\textsuperscript{2},
Hongcheng Gao\textsuperscript{10}, Heng Chang\textsuperscript{11}, jinhaozhang\textsuperscript{12}, Tianyi Bai\textsuperscript{12},
Zeno Zeng\textsuperscript{12}, Penghao Zhao\textsuperscript{2}, Yuanbo Peng\textsuperscript{12}, Key Zhang\textsuperscript{12},
Qihui Zhao\textsuperscript{1\ensuremath{\ddagger}}, Wentao Zhang\textsuperscript{2\ensuremath{\ddagger}}
\par\vspace{0.5em}
\small
\textsuperscript{1}Northeastern University\quad
\textsuperscript{2}Peking University\par
\textsuperscript{3}Nanyang Technological University\quad
\textsuperscript{4}Northwest Polytechnical University\par
\textsuperscript{5}Huazhong University of Science and Technology\par
\textsuperscript{6}SUN YAT-SEN UNIVERSITY\quad
\textsuperscript{7}Shanghai Jiao Tong University\par
\textsuperscript{8}The Hong Kong University of Science and Technology\par
\textsuperscript{9}Institute of automation, Chinese academy of science\par
\textsuperscript{10}Tsinghua University\quad
\textsuperscript{11}Tsinghua University\par
\textsuperscript{12}Tencent
\par\vspace{0.4em}
{\ttfamily\small yangyifan12@mails.neu.edu.cn}\par
\vspace{0.3em}
Code: \url{https://github.com/OpenDCAI/GameFactory-3A}
}}
\author{\GameBenchAuthorBlock}

\makeatletter
\let\OriginalMakeTitle\@maketitle
\renewcommand{\@maketitle}{%
    \OriginalMakeTitle
    \begin{center}
        \includegraphics[width=0.9\textwidth]{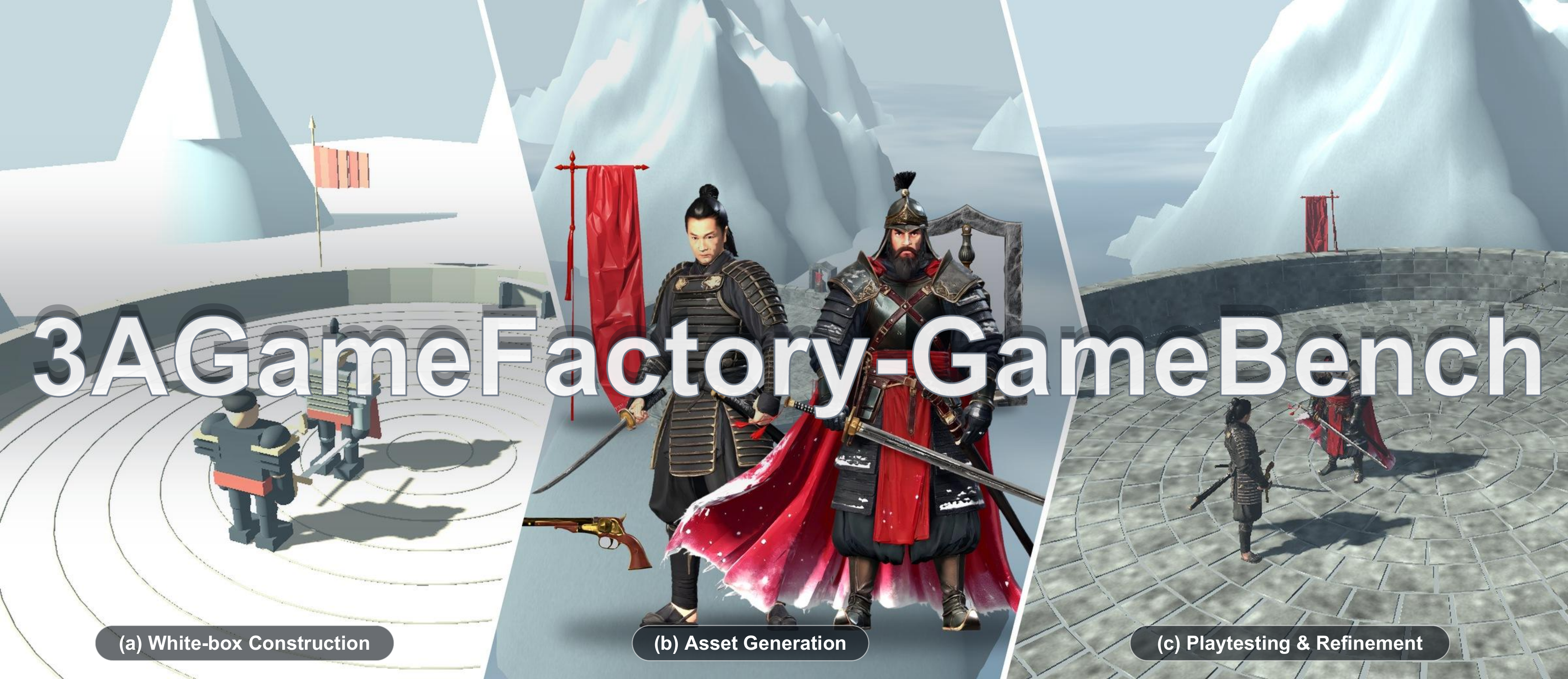}
        \par
        \vspace{0.5em}
        \refstepcounter{figure}\label{fig:teaser}
        {\small\textbf{Figure~\thefigure.} 
        Overview of our benchmark for complex game generation.
        We evaluate white-box construction, standalone asset generation,
        and playtesting with refinement, supporting stage-level diagnosis
        and assessment of the final integrated game.\par}
    \end{center}
    \vspace{1em}
}
\makeatother

\begin{document}
\maketitle

\begingroup
\renewcommand{\thefootnote}{}
\footnotetext{%
\noindent
\begin{minipage}[t]{\linewidth}
\fontsize{7}{8.5}\selectfont
\raggedright
\textsuperscript{*}Equal contribution.\enspace
\textsuperscript{\ensuremath{\dagger}}Project Leader.\\[1pt]
\textsuperscript{\ensuremath{\ddagger}}Corresponding authors:\\
Qihui Zhao:
\href{mailto:zhaoqihui@neuq.edu.cn}{\nolinkurl{zhaoqihui@neuq.edu.cn}}\\
Wentao Zhang:
\href{mailto:wentao.zhang@pku.edu.cn}{\nolinkurl{wentao.zhang@pku.edu.cn}}
\end{minipage}%
}
\endgroup
\begin{abstract}

Recent advances in large language models (LLMs) and multimodal generative models have made automated game creation increasingly promising. However, whether current systems can build a complete, complex game remains unclear, as the long production pipeline makes end-to-end evaluation difficult and existing benchmarks cover only short or narrowly scoped game-generation tasks. We present \textit{3AGameFactory-GameBench}, a full-cycle game benchmark and, to our knowledge, the first to evaluate the capability of current models to build games across the entire production pipeline. Rather than judging only the final outcome, 3AGameFactory-GameBench decomposes game production into three stages: white-box construction, standalone asset generation, and playtesting with refinement. This design enables stage-level diagnosis while retaining the final integrated game as the ultimate evaluation target. We construct multiple complex game-production cases that cover a wide range of assets and refinement tests, and evaluate LLM-based agents and state-of-the-art generative models at each stage. Our results show that current systems remain far from reliably producing complete games: reference consistency remains generally weak, while white-box quality varies substantially across models. Moreover, high-quality standalone assets do not guarantee successful integration into a playable game. We hope 3AGameFactory-GameBench provides a foundation for diagnosing bottlenecks and guiding future research on full-cycle game generation.
\end{abstract}
    
\section{Introduction}

\begin{table*}[t]
    \centering
    \caption{Comparison of \textit{3AGameFactory-GameBench} with prior game-creation benchmarks and systems. \textit{Horizon} denotes the scope of each task. \textit{Proto.} indicates whether agents construct a playable game or prototype. \textit{Asset Generation} indicates whether assets of each modality must be generated rather than provided in advance or retrieved from existing libraries. \textit{Refinement} covers asset integration (Integ.), debugging (Debug), and game feel (Feel). \textit{Runtime} indicates verification by executing the game, and \textit{Stage} indicates separate evaluation of production stages. \cmark: supported; \pmark: partially supported; \xmark: not supported.}
    \label{tab:benchmark_comparison}
    \small
    \setlength{\tabcolsep}{3pt}
    \resizebox{\textwidth}{!}{%
    \begin{tabular}{@{}lllccccccccccc@{}}
        \toprule
        & & & & \multicolumn{5}{c}{Asset Generation} & \multicolumn{3}{c}{Refinement} & & \\
        \cmidrule(lr){5-9} \cmidrule(lr){10-12}
        Benchmark & Engine(s) & Horizon & Proto.
        & Obj. & Scene & Audio & Video & Motion
        & Integ. & Debug & Feel
        & Runtime & Stage \\
        \midrule
        GameDevBench~\cite{chi2026gamedevbench}
        & Godot & task-level & \pmark
        & \xmark & \xmark & \xmark & \xmark & \xmark
        & \pmark & \xmark & \xmark
        & \pmark & \xmark \\
        GameEngineBench~\cite{la2026gameenginebench}
        & Unreal & task-level & \pmark
        & \xmark & \xmark & \xmark & \xmark & \xmark
        & \xmark & \xmark & \xmark
        & \cmark & \xmark \\
        OpenGame-Bench~\cite{jiang2026opengame}
        & Web & task-level & \cmark
        & \xmark & \xmark & \xmark & \xmark & \xmark
        & \xmark & \xmark & \xmark
        & \cmark & \xmark \\
        WebGameBench~\cite{zhang2026webgamebench}
        & Web & task-level & \cmark
        & \xmark & \xmark & \xmark & \xmark & \xmark
        & \xmark & \xmark & \xmark
        & \cmark & \xmark \\
        GameASG-Bench~\cite{zhang2026gameasg}
        & Web & task-level & \cmark
        & \xmark & \xmark & \xmark & \xmark & \xmark
        & \xmark & \xmark & \xmark
        & \cmark & \xmark \\
        GameCraft-Bench~\cite{luo2026gamecraft}
        & Godot & task-level & \cmark
        & \xmark & \xmark & \xmark & \xmark & \xmark
        & \xmark & \xmark & \pmark
        & \cmark & \xmark \\
        SWE-Game~\cite{chen2026swe}
        & Godot, Unity & task-level & \cmark
        & \xmark & \xmark & \xmark & \xmark & \xmark
        & \xmark & \cmark & \xmark
        & \cmark & \xmark \\
        AutoUE~\cite{yin2026autoue}
        & Unreal & task-level & \cmark
        & \pmark & \pmark & \xmark & \xmark & \xmark
        & \cmark & \pmark & \xmark
        & \cmark & \xmark \\
        GameXpert-Bench~\cite{chen2026gamexpert}
        & Single & multi-turn & \cmark
        & \xmark & \xmark & \xmark & \xmark & \xmark
        & \xmark & \cmark & \pmark
        & \cmark & \cmark \\
        CEGame-Bench~\cite{dong2026code}
        & 5 engines & long-horizon & \cmark
        & \xmark & \xmark & \xmark & \xmark & \xmark
        & \pmark & \xmark & \pmark
        & \cmark & \xmark \\
        \midrule
        \textbf{3AGameFactory-GameBench (Ours)}
        & 4 engines & full-cycle & \cmark
        & \cmark & \cmark & \cmark & \cmark & \cmark
        & \cmark & \cmark & \cmark
        & \cmark & \cmark \\
        \bottomrule
    \end{tabular}}
\end{table*}

Large language models (LLMs) have advanced rapidly in code generation, planning, and long-horizon agentic execution. Frontier models~\cite{anthropic2026opus55,openai2026gpt61sol,team2026kimi,zhipuglm} can now handle complex software engineering tasks, while emerging capabilities extend to 3D modeling and game development. For example, GPT-6 Astra~\cite{openai2026gpt6astra,openai2026gpt6astrablog} can create 3D models in Blender and turn them into explorable Unreal Engine~5 scenes. Meanwhile, dedicated generative models can synthesize textured 3D assets~\cite{xiang2025structured,zhao2025hunyuan3d,li2025triposg} and explorable 3D worlds~\cite{team2025hunyuanworld,sun2025worldplay}. These advances make automated game creation increasingly feasible.

However, generating complex, high-quality games remains challenging, as it requires coordinated development of gameplay mechanics, narrative, scenes, and diverse assets, followed by integration and iterative refinement. Existing benchmarks evaluate game development in real engines~\cite{chi2026gamedevbench,la2026gameenginebench,luo2026gamecraft,chen2026swe,chen2026gamexpert}, browser-based game generation~\cite{jiang2026opengame,zhang2026webgamebench,zhang2026gameasg}, and professional development tasks~\cite{sun2026agents}. However, most focus on scoped tasks rather than full-cycle production. Even long-horizon benchmarks such as CEGame-Bench~\cite{dong2026code} evaluate game generation as a single end-to-end task, overlooking the distinct capabilities required across prototyping, asset creation, and integration and refinement. Furthermore, assets are often provided in advance or retrieved from existing libraries~\cite{dong2026code,yin2026autoue}, leaving standalone asset generation largely unevaluated. These limitations motivate a benchmark that assesses game creation through realistic, stage-wise production workflows.

To address these gaps, we introduce \textit{3AGameFactory-GameBench}, a full-cycle benchmark covering three stages: (1) white-box construction from long-form requirements, with mechanics verified through player operations and runtime evidence; (2) standalone generation of 3D objects, scenes, audio, CG videos, and motions using modality-specific criteria; and (3) asset integration and game refinement, including game-feel optimization and debugging, evaluated through runtime state changes. Given the high cost of agentic generation, refinement is evaluated on relatively high-quality white-box projects with room for improvement (see supplementary material). As shown in Table~\ref{tab:benchmark_comparison}, \textit{3AGameFactory-GameBench} jointly evaluates game construction, multimodal asset generation, and refinement.

Our main contributions are as follows:
\begin{itemize}
    \item We introduce \textit{3AGameFactory-GameBench}, a full-cycle benchmark that evaluates game-generation capabilities across multiple stages of real-world game production.  
    
    \item We construct a diverse set of game-generation and asset-generation tasks, and evaluate state-of-the-art models on white-box construction, standalone asset generation, and asset integration and refinement.
    
    \item We provide a systematic analysis of model strengths and weaknesses across production stages, offering insights into the limitations and future directions of automated game generation.
\end{itemize}

\indent
\textcolor{blue}{The game-related infrastructure will be integrated into HyForge to support future research on automated game development.}

\section{Related Works}

\subsection{Large Language Models}

Large language models (LLMs) support coding agents that navigate repositories, call tools, and iteratively repair programs~\cite{yang2024swe}. Recent frontier models further expand these capabilities~\cite{anthropic2026opus55,openai2026gpt61sol,team2026kimi,zhipuglm}. This ability also extends to 3D content creation through executable code. 3D-GPT~\cite{sun20253d} and SceneCraft~\cite{hu2024scenecraft} compose procedural scenes, BlenderAlchemy~\cite{huang2024blenderalchemy} edits 3D graphics with vision-language feedback, LL3M~\cite{lu2025ll3m} builds assets through collaborating agents, and LLaMA-Mesh~\cite{wang2024llama} generates meshes directly as text. Frontier models can further build 3D scenes and reconstruct objects in professional tools~\cite{openai2026gpt6astra,openai2026gpt6astrablog}. Producing high-quality 3D content, however, is still far from producing a high-quality game, which further requires coordinating gameplay code, scenes, assets, and interactive behaviors over a long development process.

\subsection{Multimodal Generation Methods}

Dedicated generative models now cover most asset types in a game. Image generation methods~\cite{rombach2022high,podell2024sdxl,labs2025flux,wu2025qwen} produce concept art, textures, and reference images, and 3D generation methods~\cite{xiang2025structured,zhao2025hunyuan3d,li2025triposg} turn text or images into textured 3D objects. World generation methods~\cite{team2025hunyuanworld,bruce2024genie,sun2025worldplay} build explorable or interactive environments, and video generation methods~\cite{kong2024hunyuanvideo,wan2025wan,gao2025seedance} synthesize cinematic clips. Audio generation methods~\cite{kreuk2022audiogen,liu2023audioldm,liu2024audioldm,copet2023simple,evans2025stable} create sound effects and music, and motion generation methods~\cite{guo2024momask,xie2024omnicontrol} animate characters. Related work investigates reinforcement learning for text-to-3D generation~\cite{tang2026we}, feed-forward 3D scene editing with residual field prediction~\cite{zhu2026vggt}, and agentic rigging and complex motion generation for diverse 3D assets~\cite{zeng20263agamefactory}. Openworldlib~\cite{team2026openworldlib} provides a unified codebase and definition of advanced world models, while Zeng et al.~\cite{zeng2026research} discuss why world-model research should extend beyond injecting world knowledge into specific tasks. These models are usually evaluated in isolation with modality-specific metrics. Few benchmarks measure how well such assets serve a complex multimodal pipeline like game generation, where they must satisfy gameplay requirements, stay consistent with references, and be integrated into a running engine.

\subsection{Agentic Evaluation}

Agent benchmarks have moved from isolated repository fixes~\cite{jimenez2024swe} to hard terminal tasks~\cite{merrill2026terminal} and long-horizon professional work~\cite{sun2026agents}. ProgramBench~\cite{yang2026programbench} evaluates rebuilding programs from scratch. Our benchmark extends agent evaluation to game-production tasks involving asset creation, integration, and playtesting. Game benchmarks evaluate scoped engine tasks~\cite{chi2026gamedevbench,la2026gameenginebench}, browser games~\cite{jiang2026opengame,zhang2026webgamebench,zhang2026gameasg}, and complete games in real engines~\cite{luo2026gamecraft,chen2026swe,chen2026gamexpert,yin2026autoue,dong2026code}. Most of them judge only the final artifact and rely on provided or retrieved assets, leaving asset generation and targeted refinement unevaluated. Our benchmark instead follows the production workflow and evaluates white-box construction, standalone asset generation, and asset integration with refinement, so that failures can be diagnosed stage by stage while the final game remains the ultimate target.

\section{\textit{3AGameFactory-GameBench}}

To evaluate the effectiveness of current models in generating games for complex real-world scenarios, we build \textit{3AGameFactory-GameBench} following the actual game-production workflow. We first introduce the evaluation pipeline and the collected tasks, then describe the generation and evaluation of each stage, and finally summarize how the results are scored.

\subsection{Evaluation Pipeline and Data Collection}

\begin{figure*}[t]
    \centering
    \includegraphics[width=0.98\textwidth]
    {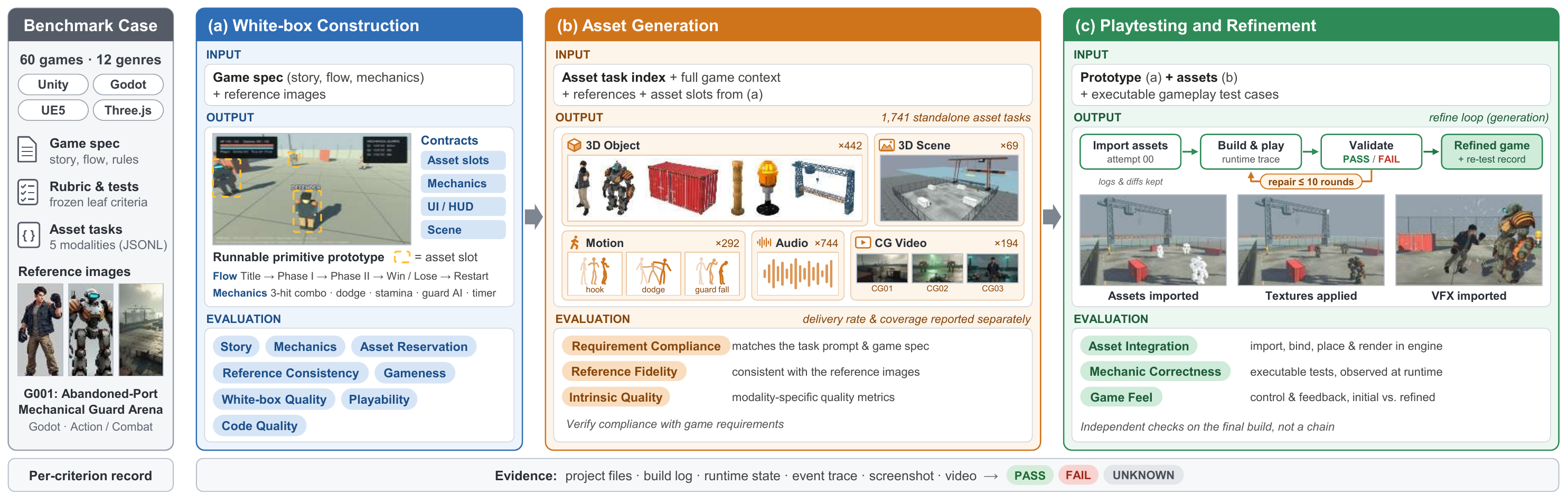}
    \caption{The three-stage benchmark pipeline.
    (a) White-box construction evaluates the initial playable prototype.
    (b) Asset generation evaluates standalone assets before integration.
    (c) Playtesting and refinement evaluates asset integration,
    runtime mechanics, and the refined game experience.
    Each stage records its own evidence and verification status.}
    \label{fig:benchmark_pipeline}
\end{figure*}

Complex game production involves interdependent stages, making final-outcome evaluation insufficient for diagnosing failures. As shown in Figure~\ref{fig:benchmark_pipeline}, we decompose game generation into white-box construction, asset generation, and playtesting with refinement. Full-cycle denotes coverage of all three stages, which are evaluated separately, with refinement starting from shared projects. Each task is defined as $\tau=(R,I,\mathcal{A},E)$, where $R$ is the requirement document, $I$ the reference images, $\mathcal{A}=\{a_k\}$ the frozen asset tasks, and $E$ the target engine. The three stages are formulated as follows:
\begin{align}
W &= \mathcal{M}_{\mathrm{wb}}(R, I, E), \label{eq:stage1}\\
x_k &= \mathcal{G}_{m_k}(a_k \mid R, I_k, S_W), \quad a_k\in\mathcal{A}, \label{eq:stage2}\\
P^{(t)} &= \begin{cases} \mathcal{M}_{\mathrm{int}}(W, X, S_W), & t=0,\\ \mathcal{M}_{\mathrm{rep}}\big(P^{(t-1)}, V(P^{(t-1)})\big), & 1\le t\le T, \end{cases} \label{eq:stage3}
\end{align}
where $W$ is the white-box project, $S_W$ the asset slots it reserves, $\mathcal{G}_{m_k}$ the generation pipeline for the modality $m_k$ of task $a_k$, $I_k$ its reference image, $X=\{x_k\}$ the generated assets, $V(\cdot)$ the validation evidence of a build, and $T$ the maximum number of repair rounds.

We collect 60 game-generation tasks across 12 genres (five tasks each), targeting four engines: Unity, Godot, Three.js, and Unreal Engine~5. The tasks are divided into three difficulty tiers: S (20), M (27), and L (13). Each requirement document averages 14K characters and specifies the game world, story, UI, and mechanics through player inputs, preconditions, state changes, and feedback. The tiers scale in complexity, requiring 8, 12, and at least 20 independently verified mechanics, respectively, and an average of 24, 32, and 36 assets. Some tasks also involve multiple real clients. In total, the benchmark covers 1,741 asset-generation tasks across five modalities: 3D objects, 3D scenes, motions, audio, and CG videos. Task-construction details are provided in the supplementary material.

\subsection{White-box Construction}

Before asset generation, we evaluate game mechanics using a runnable white-box prototype. Given the requirements, reference images, and target engine, an agent follows Eq.~\eqref{eq:stage1} to implement the story flow, core loop, inputs, game states, win/loss conditions, UI, and asset dependencies using primitives and placeholders, without asset generation models. The prototype preserves referenced objects' shapes, proportions, and main colors, while reserving stable asset IDs, slots, attachment points, and animation, audio, and VFX interfaces as $S_W$ for subsequent stages. Agents must build, launch, and play the game, not merely generate code.

\begin{figure}[t]
    \centering
    \includegraphics[width=0.92\linewidth]{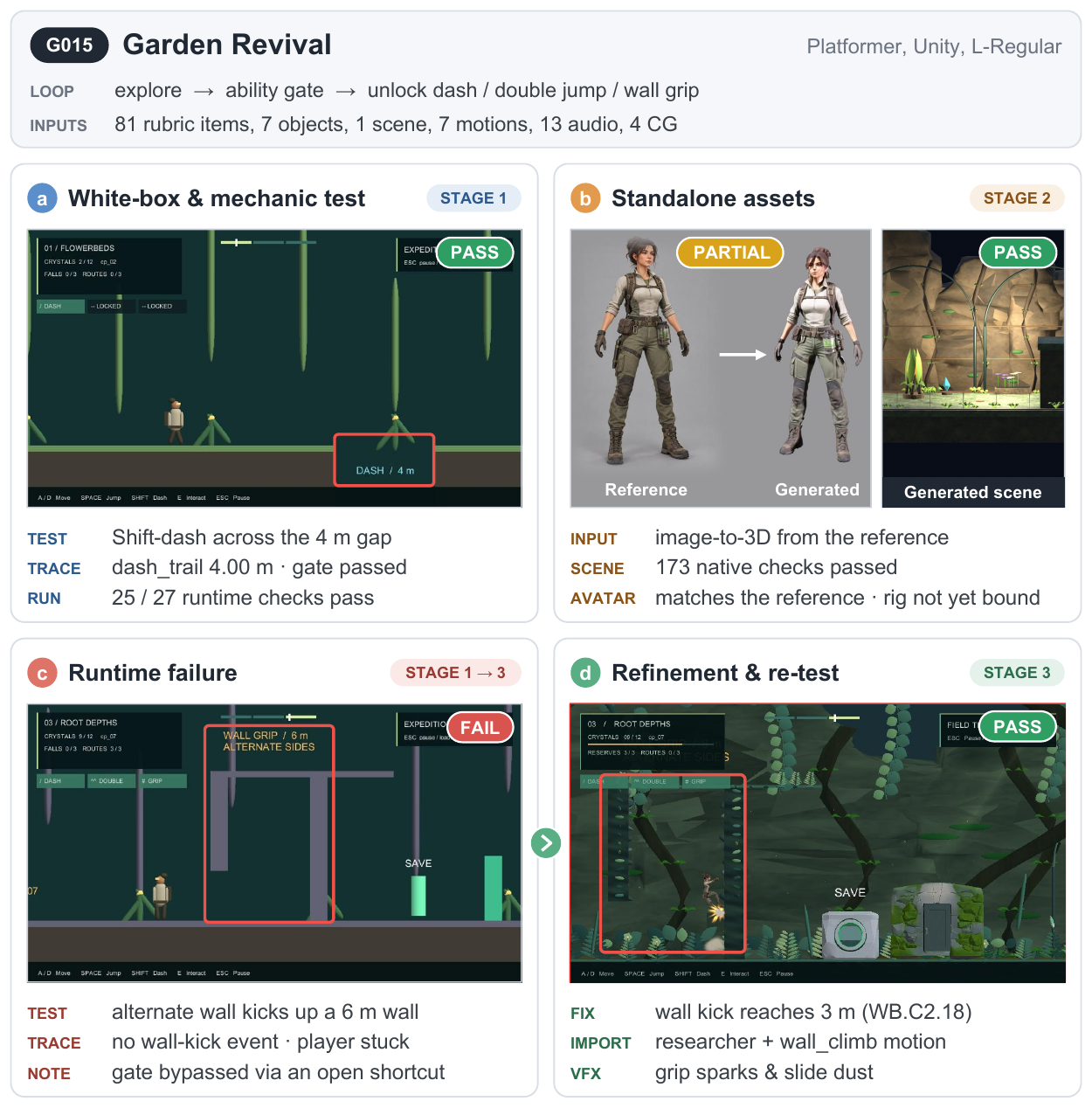}
    \caption{Randomly selected representative cases illustrating stage-level evaluation, runtime failure detection, and refinement outcomes.}
    \label{fig:evaluation_cases}
\end{figure}

We evaluate prototypes along eight dimensions: story completeness, mechanic completeness, asset reservation, reference consistency, white-box quality, gameness, playability, and code quality. Reference consistency measures fidelity to reference images, while white-box quality assesses visual coherence in scene layout, object representation, and rendering. Playability checks whether the delivered build launches and its implemented mechanics operate without observed bugs under the executed tests. It does not require all requested mechanics to exist and does not certify a complete game; missing requested mechanics are assessed under mechanic completeness. Each required mechanic is translated into acceptance criteria specifying player operations, preconditions, and expected runtime evidence. We execute these operations on the actual build and record frames, videos, state traces, and event traces. Figure~\ref{fig:evaluation_cases}(a) shows a successful dash with a verified \(4\,\mathrm{m}\) displacement, while Figure~\ref{fig:evaluation_cases}(c) shows a failed wall-kick with no triggered event and a stuck player. Checks with unmet preconditions are marked as Unknown rather than Fail. Detailed dimension definitions are provided in the supplementary material.

\subsection{Asset Generation}

Once the mechanics are in place, high-quality assets replace the white-box placeholders. Each frozen asset task is independently generated following Eq.~\eqref{eq:stage2} and routed to a modality-specific pipeline, such as image-to-3D for characters or text-to-audio for sound effects. Generation considers not only task prompts but also the game synopsis and gameplay, task requirements, reference images, and white-box reserved slots, ensuring assets fit the game's usage, scale, orientation, attachment, and style. Failed tasks must be explicitly reported rather than skipped or merged.

Each task is evaluated on requirement compliance, consistency, and intrinsic quality. Consistency is assessed in the overall game context, considering available asset references. Modality-specific metrics and rubric coverage are detailed in the supplementary material. Figure~\ref{fig:evaluation_cases}(b) shows a character that only partially matches its reference image, receiving reduced reference fidelity, while the generated scene meets its applicable criteria.

\subsection{Playtesting and Refinement}

In the final stage, the agent integrates generated assets into the white-box and refines the game following Eq.~\eqref{eq:stage3}. It replaces placeholders using reserved asset IDs and slots, verifies asset properties and bindings, and builds and plays through the game while recording runtime evidence. In each subsequent repair round, the agent analyzes previous validation results, identifies faults across assets, mechanics, UI, scenes, and configurations, applies minimal fixes, and re-tests the build. Requirements and generated assets must remain unchanged, and core gameplay cannot be removed. Repair outcomes are evaluated through external validation, with the detailed evaluation protocol provided in the supplementary material.

We evaluate the final build along four dimensions: debugging, game-feel improvement, asset import, and texturing. Debugging measures whether issues identified in the white-box stage are resolved. Game-feel improvement assesses improvements in control responsiveness, interaction smoothness, and gameplay feedback, including VFX. Asset import evaluates whether generated models, animations, audio, and video are correctly imported, instantiated, and bound to their intended slots and components. Texturing checks whether imported assets retain correctly loaded textures without missing or corrupted texture data.

\subsection{Evaluation}

Across all three stages, dedicated scripts independently evaluate delivered projects and assets. White-box construction and refinement follow a script--record--judge process: evaluator models plan tests and judge runtime evidence captured by engine adapters, while scripts compute metrics and scores. During benchmark development, Opus covered a broader range of verifiable mechanics and checks, whereas Sol's evidence-based judgments better matched our direct gameplay assessments. We therefore use Sol 6.1 for white-box and refinement planning and judging to control evaluation cost. Asset generation retains modality-specific evaluators and metrics. Evaluators receive anonymized project copies, task materials, and frozen rubrics, without access to agent identities or production transcripts. Checks run only when prerequisites are met. Further details and coverage rules are provided in the supplementary material.

Each check $j$ receives a verdict $v_j\in\{\textsc{Pass},\textsc{Fail},\textsc{Unknown}\}$. The score and coverage of dimension $c$ are defined as
\begin{equation}
\mathrm{S}_c=\frac{\sum_{j\in\mathcal{K}_c} w_j\, r(v_j)}{\sum_{j\in\mathcal{K}_c} w_j}, \qquad
\mathrm{Cov}_c=\frac{\sum_{j\in\mathcal{K}_c} w_j}{\sum_{j\in c} w_j},
\label{eq:score}
\end{equation}
where $\mathcal{K}_c$ contains checks with known verdicts and $w_j$ denotes their weights. We set $r(\textsc{Pass})=1$ and $r(\textsc{Fail})=0$, excluding Unknown checks from scoring while retaining them in coverage. Dimension scores are reported in the main tables, with coverage and details on game-level averaging and modality-specific scales provided in the supplementary material. Refinement results are not aggregated into an overall score.

\section{Experiment}

\begin{table*}[t]
    \centering
    \caption{White-box construction results across eight evaluation dimensions.}
    \label{tab:whitebox_results}
    \small
    \setlength{\tabcolsep}{4pt}
    \begin{tabular*}{\textwidth}{@{\extracolsep{\fill}}llcccccccc@{}}
        \toprule
        \textbf{Harness}
        & \textbf{Model}
        & \shortstack{Story\\Completeness}
        & \shortstack{Mechanic\\Completeness}
        & \shortstack{Asset\\Reservation}
        & \shortstack{Reference\\Consistency}
        & \shortstack{White-box\\Quality}
        & Gameness
        & Playability
        & \shortstack{Code\\Quality} \\
        \midrule
        Claude Code & Opus-5.5
        & \textbf{95.24} & \textbf{69.85} & \textbf{77.98} & \textbf{46.43} & \textbf{77.11} & \textbf{80.47} & \textbf{100} & \textbf{95.24} \\
        Codex & Astra
        & 93.97 & 67.44 & 71.97 & 34.76 & 62.09 & 79.00 & 99.15 & 86.21 \\
        Codex & Sol-6.1
        & 87.93 & 67.00 & 75.64 & 27.26 & 58.02 & 78.13 & 96.15 & 82.76 \\
        Kimi Code & Kimi-K3
        & 62.50 & 52.21 & 64.87 & 12.03 & 47.15 & 66.53 & 92.59 & 86.11 \\
        Zcode & GLM-5.3
        & 95.00 & 40.94 & 56.98 & 4.17 & 27.43 & 53.61 & 93.94 & 90.00 \\
        \bottomrule
    \end{tabular*}
\end{table*}
\begin{figure*}[t]
    \centering
    \includegraphics[width=0.94\textwidth]{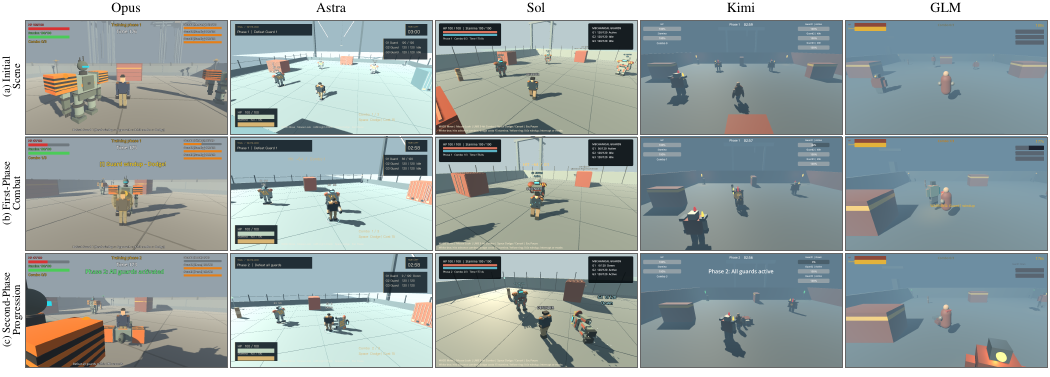}
    \caption{Randomly selected comparisons of white-box prototypes generated for matched game requirements. The figure shows rendered scenes and evidence of implemented mechanics across agents.}
    \label{fig:whitebox_comparison}
\end{figure*}

\begin{table}[t]
    \centering
    \caption{3D object generation comparison}
    \label{tab:object_results}
    \small
    \setlength{\tabcolsep}{3pt}
    \begin{tabular*}{\linewidth}{@{\extracolsep{\fill}}lcccc@{}}
        \toprule
        \textbf{Method} & Req. & Fidelity & Quality  \\
        \midrule
        {Meshy} & 70.03 & 76.33 & \textbf{78.77} \\
        {Tripo} & \textbf{70.92} & \textbf{76.58} & 76.16  \\
        \bottomrule
    \end{tabular*}
\end{table}

\begin{table}[t]
    \centering
    \caption{3D scene generation comparison. Visual Quality is the mean MUSIQ score across six fixed views. Mesh and texture results are reported in the supplementary material.}
    \label{tab:scene_results}
    \small
    \setlength{\tabcolsep}{3pt}
    \begin{tabular*}{\linewidth}{@{\extracolsep{\fill}}lccc@{}}
        \toprule
        \textbf{Method} & Req. & Fidelity & Visual Quality  \\
        \midrule
        {World Labs} & \textbf{63.89} & \textbf{52.08} & 57.86  \\
        {HY-world-2.1} & 26.67 & 38.75 & \textbf{67.73}  \\
        {Opus-5.5} & 13.89 & 24.53 & 64.63  \\
        {Opus-5.5 + Meshy} & 22.73 & 25.63 & 64.41  \\
        \bottomrule
    \end{tabular*}
\end{table}

\begin{table}[t]
    \centering
    \caption{Audio generation comparison. The first two rows report sound effect generation results, while the last two rows report dialogue generation results.}
    \label{tab:audio_results}
    \small
    \setlength{\tabcolsep}{3pt}
    \begin{tabular*}{\linewidth}{@{\extracolsep{\fill}}lccc@{}}
        \toprule
        \textbf{Method} & Req. & Quality \\
        \midrule
        ElevenLabs SFX v2 & 15.64 & 63.27  \\
        Stable Audio 3 Large & \textbf{16.34} & \textbf{63.83}  \\
        \midrule
        ElevenLabs Multilingual v2 & 57.89 & \textbf{75.96}  \\
        MiniMax 2.8 HD & \textbf{92.11} & 74.13  \\
        \bottomrule
    \end{tabular*}
\end{table}

\begin{table}[t]
    \centering
    \caption{Comparison of video generation models under reference-image-conditioned settings. Setting A uses the original prompt with a reference image, whereas Setting B uses an Opus-refined prompt with the same reference image.}
    \label{tab:video_results}
    \begin{tabular*}{\linewidth}{@{\extracolsep{\fill}}lcccc@{}}
        \toprule
        Method & Req. & Consistency & Quality \\
        \midrule
        Seedance (A) & 79.71 & 56.00 & 68.26 \\
        Seedance (B) & \textbf{79.85} & \textbf{72.50} & \textbf{70.82} \\
        MiniMax H3 (A)       & 74.80 & 56.50 & 69.31 \\
        MiniMax H3 (B)       & 77.29 & 65.00 & 70.20 \\
        \bottomrule
    \end{tabular*}
\end{table}

\begin{table}[t]
    \centering
    \caption{
    Motion generation results across four agent--backend
    configurations. Req., Game, and Nat. \& Plaus. denote
    requirement match, game match, and naturalness and
    plausibility, respectively. Scores range from 1 to 5,
    with higher values indicating better performance.
    Bold indicates the best result in each dimension.
    }
    \label{tab:motion_results}
    \small
    \setlength{\tabcolsep}{3pt}
    \begin{tabular*}{\linewidth}
    {@{\extracolsep{\fill}}lccc@{}}
        \toprule
        \textbf{Agent + Backend}
        & \textbf{Req.}
        & \textbf{Game}
        & \textbf{Nat. \& Plaus.} \\
        \midrule
        Claude Opus 5.5 + MoMask
        & 2.1818 & 2.1236 & 2.7418 \\

        GPT-6.1-Sol + MoMask
        & 2.1055 & 2.1055 & 2.7818 \\

        GPT-6.1-Sol + OmniControl
        & \textbf{2.2327}
        & \textbf{2.2145}
        & \textbf{2.8909} \\

        GPT-6.1-Sol + UniMate
        & 1.9708 & 1.9345 & 2.5455 \\
        \bottomrule
    \end{tabular*}
\end{table}
\begin{table*}[t]
    \centering
    \caption{Capability-specific refinement results under matched initial project conditions.}
    \label{tab:refinement_results}
    \small
    \setlength{\tabcolsep}{8pt}
    \begin{tabular*}{\textwidth}{@{\extracolsep{\fill}}llcccc@{}}
        \toprule
        \textbf{Harness}
        & \textbf{Model}
        & \textbf{Debugging}
        & \shortstack{\textbf{Game-feel}\\\textbf{Improvement}}
        & \textbf{Asset Import}
        & \textbf{Texturing} \\
        \midrule
        Claude Code & Opus-5.5
        & \textbf{77.38} & \textbf{79.51} & \textbf{76.53} & \textbf{59.26} \\
        
        Codex & Astra
        & 66.67 & 74.59 & 71.40 & 48.37 \\

        Codex & Sol-6.1
        & 62.38 & 69.67 & 58.09 & 45.83 \\

        Zcode & GLM-5.3
        & 54.29 & 61.86 & 35.63 & 38.33 \\

        Kimi Code & Kimi-K3
        & 43.06 & 44.07 & 21.32 & 17.29 \\
        \bottomrule
    \end{tabular*}
\end{table*}

\begin{figure*}[t]
    \centering
    \includegraphics[width=0.95\textwidth]{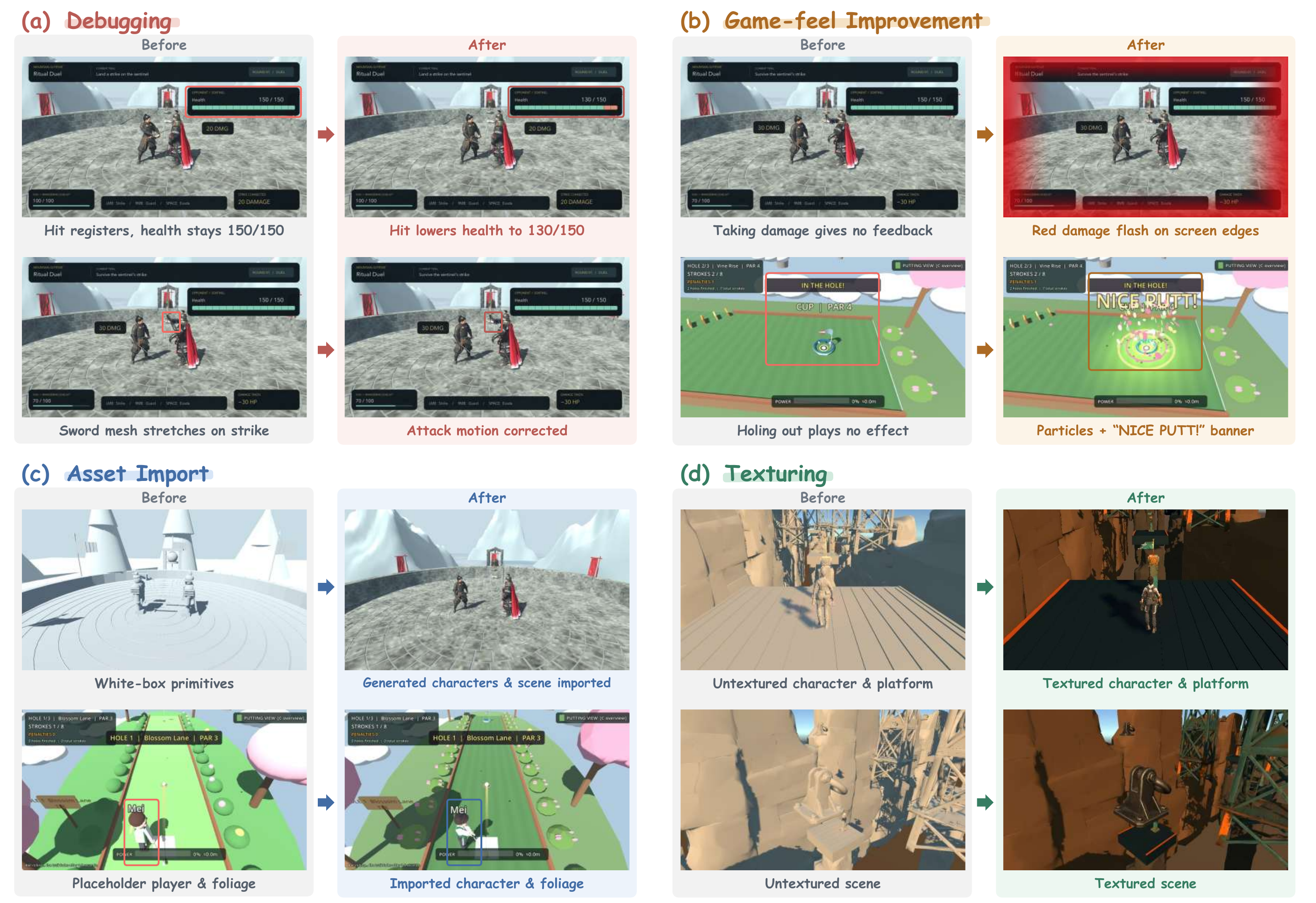}
    \caption{Before-and-after comparisons for four targeted refinement capabilities: (a) debugging, (b) game-feel improvement, (c) asset import, and (d) texturing.}
    \label{fig:refinement_comparison}
\end{figure*}

\subsection{Experimental Setup}

We conduct experiments on 60 game specifications, comprising 20 small (S), 27 medium (M), and 13 large (L) tasks, including one large stress-test task. The pipeline runs on a macOS host and supports Unity, Godot, Three.js, and Unreal Engine 5. Each specification defines the target engine, gameplay requirements, and evaluation criteria. We compare stage-specific methods under consistent requirements and evaluation protocols, focusing on frontier agent configurations with strong coding and long-context capabilities.

\paragraph{White-box Construction.}
We evaluate five coding-agent configurations: Claude Code (Opus 5.5), Codex (Astra), Codex (Sol 6.1), Kimi Code (Kimi K3), and Zcode (GLM 5.3). Each agent is tested on all 60 specifications with identical requirements, reference images, and engine-specific instructions. The unit of comparison is the complete agent configuration, including its model, harness, and tool workflow; these experiments assess agent capabilities rather than isolate the contribution of the foundation model. Agents construct playable prototypes implementing the core gameplay loop using primitives and placeholder assets, while preserving the interfaces required for subsequent asset integration. Asset generation and integration are disabled to isolate white-box construction capabilities. Time budgets are 60, 90, and 120 minutes for small, medium, and large tasks, respectively.

\paragraph{Asset Generation.}
We evaluate five modalities: 3D objects, 3D scenes, audio, CG videos, and motion. For each modality, we compare representative generation models and agent--backend configurations. Claude Opus 5.5 handles asset-specific input preprocessing. For video generation, we compare original and Opus-refined prompts to investigate the effect of prompt refinement. For motion generation, we evaluate different combinations of agent models and generation backends. This stage assesses both asset quality and compliance with game-specific requirements.

\paragraph{Capability-specific Refinement.}
To limit refinement costs, we select 13 large-tier Unity and Unreal Engine tasks as challenging integration cases. All agents start from identical Sol 6.1-generated white-box projects and receive the same Meshy-generated 3D object assets from Stage 2, ensuring matched inputs rather than agent-specific Stage 1 outputs. Evaluations of the other Stage 2 modalities are presented in the supplementary material. Five configurations are evaluated on debugging, game-feel improvement, asset import, and texturing, with up to 10 repair rounds of 30 minutes each. Task selection and shared inputs are detailed in the supplementary material.

\subsection{Main Results}

\paragraph{White-box Construction.}
Table~\ref{tab:whitebox_results} presents quantitative results across eight dimensions, while Figure~\ref{fig:whitebox_comparison} shows representative prototypes under matched requirements.

Opus achieves the highest white-box scores, followed by Astra. Opus excels at translating complex specifications into coherent gameplay systems and preserving objects and spatial relationships in reference images. Astra also performs strongly in mechanic implementation and visual construction. Sol provides a capable baseline, particularly in gameplay mechanics and interactions. Kimi produces visually appealing interfaces but shows less consistent project quality and reference fidelity. GLM exhibits weaker construction capabilities, with more frequent compilation and build issues, sometimes accompanied by purple or magenta rendering artifacts.

High Playability scores indicate that implemented mechanics operate without observed bugs in executed tests, but do not imply mechanic completeness or a complete game. Moreover, code quality does not necessarily correlate with project quality, as organized code may still produce compilation, rendering, or runtime failures. This highlights the need to evaluate both source code and project behavior.

\paragraph{Asset Generation.}

Tables~\ref{tab:object_results}--\ref{tab:motion_results} summarize generation results across five asset modalities. The evaluated methods exhibit different trade-offs in requirement alignment, reference consistency, and intrinsic quality, with no single method consistently outperforming others.

For 3D objects, Tripo generally performs better in requirement compliance and reference fidelity, whereas Meshy offers higher intrinsic quality (Table~\ref{tab:object_results}). 

For 3D scenes, LLM agents can directly construct scenes with reasonable quality, although their results generally lag behind specialized scene generation services such as HY-World-2.1 and World Labs. Alternatively, LLM agents can plan scene layouts, generate assets with Meshy, and compose them into complete scenes.

For motion generation, differences among agent--backend configurations are relatively limited, with GPT-6.1 combined with OmniControl achieving the strongest overall performance (Table~\ref{tab:motion_results}). The generated motions can also be invoked through agent workflows and integrated into game projects.

Audio models exhibit different strengths in sound effects and dialogue (Table~\ref{tab:audio_results}). While sound effect models achieve comparable intrinsic quality, MiniMax provides stronger dialogue requirement compliance, whereas ElevenLabs achieves slightly better speech quality.

For video generation, Opus-refined prompts improve reference consistency for both Seedance and MiniMax, resulting in higher overall scores (Table~\ref{tab:video_results}). This suggests that LLM-assisted prompt refinement can better align generated videos with game-specific requirements.

Overall, current generative models can produce reusable assets across multiple modalities, but standalone generation quality does not guarantee successful project integration, motivating the subsequent refinement stage.

\paragraph{Capability-specific Refinement.}

Table~\ref{tab:refinement_results} compares agent capabilities across four refinement tasks, while Figure~\ref{fig:refinement_comparison} presents representative before-and-after results.

Claude Code (Opus) achieves the highest refinement scores, followed by Codex (Astra), while Codex (Sol) performs less strongly. Opus excels in asset import and texturing, including placeholder replacement, material configuration, and skeleton-based motion integration. Astra performs similarly but less consistently.

GLM and Kimi encounter greater difficulties in complex integration tasks. Asset imports may stall, and incorrect or incomplete skeleton bindings can prevent generated motions from working as intended.

These results highlight that refinement requires more than asset generation: agents must understand existing project structures, coordinate asset replacement and subsystem configurations, and verify the resulting behavior at runtime. The substantial performance differences further demonstrate the challenges of integrating generated assets into existing game projects.

\subsection{Analysis of Long-horizon Game Construction}

As shown in Table~\ref{tab:whitebox_results} and Figure~\ref{fig:whitebox_comparison}, long-horizon game construction remains challenging for current agents, with Unity and Unreal Engine projects often exhibiting missing scene or map files, misconfigured components, and unresolved dependencies. Some mechanics are also partially implemented or declared in code without functional logic. Nevertheless, Opus, Astra, and Sol can construct non-trivial multi-client interactions, with Opus demonstrating particularly strong capabilities. These findings highlight the gap between code generation and functional game construction, underscoring the need for runtime verification.

\paragraph{Asset Integration and Iterative Refinement.}
Asset integration involves more than generating and importing individual assets. Generated models may fail to replace placeholders, animations may have incorrect skeleton bindings, and textures may not be assigned to the corresponding materials. Addressing these issues requires coordinated modifications to project structures and asset references, followed by runtime verification, making integration a key challenge in long-horizon game production. Recorded integration examples and diagnostics are provided in the supplementary material.

\paragraph{From Functional Prototypes to Complete Games.}
Overall, the three stages address complementary challenges: white-box construction establishes project structures and gameplay logic, asset generation provides multimodal content, and refinement integrates these components into a coherent game. Neither functional mechanics nor high-quality assets alone guarantee a complete game; success requires consistency across specifications, project structures, gameplay logic, assets, and runtime behavior.

\section{Conclusion}

We present \textit{3AGameFactory-GameBench}, a full-cycle benchmark for evaluating complex real-world game generation following actual production workflows. Its 60 tasks cover 12 genres, four engines, and three difficulty tiers across white-box construction, asset generation, and playtesting with refinement, enabling diagnosis of failures at each stage. In the white-box stage, agents achieve high code quality but show limited mechanic completeness and low reference consistency. In the asset stage, motion generation scores remain below the midpoint across all three dimensions, while prompt refinement improves reference consistency in video generation. In the refinement stage, high quality standalone assets do not guarantee playability, and some implemented mechanics still fail at runtime. These findings highlight the need for better reference adherence, runtime gameplay verification, and asset generation that accounts for game context. We hope \textit{3AGameFactory-GameBench} advances the development of complete, high quality game generation.

\section*{LLM Usage Statement}

Large language models (LLMs) were used solely as writing assistants for language polishing and grammar checking. They were not involved in research ideation, method design, experimental implementation, data analysis, or result interpretation. All scientific content, claims, and conclusions were developed by the authors, who reviewed all edits made with LLM assistance and take full responsibility for the manuscript. The use of LLM agents as evaluation subjects in our benchmark is an integral part of the research and is described in the main paper.

{
    \small
    \bibliographystyle{ieeenat_fullname}
    \bibliography{main}
}

\clearpage
\setcounter{page}{1}
\maketitlesupplementary

\section{Additional Benchmark and Evaluation Details}
\label{app:coverage_vfx}

\subsection{Task Construction and Shared Refinement Inputs}
\label{app:data_construction}
The 60 game specifications are based on initial requirements written by the authors. Qwen generates the reference images~\cite{wu2025qwen}. Benchmark construction is separate from scored refinement runs and does not provide corrective feedback during those runs.

\paragraph{Refinement task selection.}
\label{app:refinement_setup}
To limit the cost of iterative refinement, the comparison uses the 13 large-tier Unity and Unreal Engine tasks, which provide challenging integration cases. All agents start from the same Sol-generated initial project for each task, chosen as a relatively capable baseline with substantial scope for refinement. For the main-paper refinement comparison, all agents receive the same Meshy-generated 3D object assets. Beyond this comparison, we provide a supplementary modality-wise import evaluation using shared modality-specific asset inputs, covering 3D scenes, audio, motion, and CG video. Section~\ref{app:modality_import} details the import checks for these additional modalities. This controlled setup compares refinement capabilities from a common starting point; it does not measure each system refining its own white-box output. Human viewing supplies no corrective feedback during the scored runs.

\subsection{Evaluator Roles, Aggregation, and Coverage}
\paragraph{Separate generation and evaluation.}
\label{app:judge_reliability}
Dedicated evaluation scripts assess the delivered artifacts in sessions separate from generation across white-box construction, asset generation and refinement. Generation agents implement projects and prepare assets, including rigging, retargeting and motion binding. The evaluation scripts load the deliveries, orchestrate evidence collection, invoke the configured metrics or evaluator models, and aggregate the resulting scores. Model-assisted planning and rubric judgments belong to this evaluation pipeline. Evaluation operates on a copy of the delivered project; any launch-compatibility repair is documented and preserves core gameplay.

For plan--record--judge evaluation, the evaluator receives a case-scoped copy of the delivered project, along with the original task requirements, reference materials, target-engine configuration, and frozen rubric. Only the project subtree at or below the task directory (e.g., the delivered project under \texttt{G001\_port\_guard\_arena/}) is presented to the evaluator; the model-named parent \texttt{claude\_ops5p5/} and the absolute storage path are not shown. The generator's model or harness identity and its production transcript are not supplied as evaluation metadata. The evaluator plans tests and judges the recorded native evidence in a session separate from generation; engine adapters launch the build and capture the runtime evidence. The project files themselves are retained unchanged in the anonymous copy.

\paragraph{Feedback and final judgments.}
\label{app:refinement_feedback}
Refinement agents receive automated build, file and runtime diagnostics and use them to guide repairs. Dedicated evaluation scripts assess the saved refined projects and produce the reported results. Deterministic checks establish facts such as build outcomes and recorded project state; separately invoked evaluator models interpret behavior and appearance against the rubric. Human viewing does not supply corrective feedback or additional repair rounds. Sol 6.1~\cite{openai2026gpt61sol} is the planner and judge for both the white-box and refinement evaluations. Asset evaluation retains the modality-specific evaluator models and metrics described below.

\paragraph{Planner and judge selection.}
Based on practical use during benchmark development, Opus~\cite{anthropic2026opus55} plans covered a broader range of verifiable mechanics and checks than Sol plans, while Sol's judgments were more aligned with human judgments. Considering this alignment and the evaluation cost, we select Sol 6.1 for white-box and refinement planning and judging. The reported coverage records the extent of checks for which the collected evidence supports a definite verdict.

\paragraph{Aggregation and score scales.}
\label{app:aggregation}
For game-level results, each dimension is first computed within a game, then averaged equally across games with a defined score. An entirely UNKNOWN dimension has no conditional score and is reported as unscored rather than filled with zero. The PASS/FAIL mapping in the main paper describes binary checks. For graded checks, we distinguish numerical credits of 0, 0.1, 0.5 and 1 and use the corresponding credit in the numerator of the same weighted-average scoring equation; the treatment of UNKNOWN and the coverage definition are unchanged. A confirmed missing implementation or reproduced basic bug receives 0. The Mechanic Completeness and Gameness protocols retain the highest supported level among 0.1, 0.5 and 1: valid implemented code, observed basic functionality, and a native result frame demonstrating the intended outcome, respectively. Scores are expressed as percentages in the tables, corresponding to levels of 10, 50 and 100. These levels are not added together. Gameness weights layout, guidance and feedback equally, with equal item weights within each group. The motion comparison instead retains three separate 1--5 scales and per-motion averaging.

\paragraph{Coverage includes definite failures.}
A check is \emph{decidable} when source code, project state or runtime evidence supports a definite verdict. A confirmed bug or missing implementation is therefore covered, even though it fails. Insufficient evidence produces UNKNOWN. For equally weighted checks,
\[
 \mathrm{Coverage}=100\,\frac{N_{\rm pass}+N_{\rm fail}}
 {N_{\rm pass}+N_{\rm fail}+N_{\rm unknown}}.
\]
Grouped or weighted dimensions use the same weights and aggregation units as their scores. Coverage measures how much can be judged; it is neither a success rate nor confidence in judge correctness. UNKNOWN checks remain in its denominator, while inapplicable checks are excluded. Coverage and conditional score must refer to the same projects and scoring revision to be interpreted together.

\subsection{Human Review of Automated Ratings}
\label{app:human_rating_agreement}
\paragraph{Review protocol.}
The authors assessed 40 sampled rubric checks—20 from white-box construction and 20 from refinement—using the corresponding requirements, frozen rubrics, and recorded evidence, including runtime frames and, where needed, logs and source code. The sample contains 10 checks each for Mechanic Completeness, Gameness, Debugging, and Game-feel Improvement, balanced across the five evaluated agent configurations. Checks were randomly sampled from projects with available saved evidence, without selecting by automated score.

\paragraph{Agreement results.}
Table~\ref{tab:human_rating_agreement} compares the final human ratings with the saved automated ratings. Overall verdict agreement was 80.0\% (32/40), including one shared UNKNOWN verdict. Among the 36 checks with numerical ratings from both sides, exact numerical agreement was 86.1\% (31/36). The eight discrepancies comprised five numerical disagreements and three checks rated UNKNOWN by the author but assigned numerical scores by the automated evaluator. UNKNOWN is retained as a separate verdict and is not converted to zero.

\begin{table}[t]
    \centering
    \caption{Human--automated rating agreement on 40 rubric checks. Overall agreement includes a shared UNKNOWN verdict; numerical agreement excludes UNKNOWN ratings.}
    \label{tab:human_rating_agreement}
    \small
    \setlength{\tabcolsep}{4pt}
    \renewcommand{\arraystretch}{1.12}
    \begin{tabular*}{\columnwidth}{@{\extracolsep{\fill}}lr@{}}
        \toprule
        \textbf{Measure} & \textbf{Result} \\
        \midrule
        Reviewed checks & 40 \\
        Overall verdict agreement & 32/40 (\textbf{80.0\%}) \\
        Both ratings numerical & 36/40 \\
        Exact numerical agreement & 31/36 (\textbf{86.1\%}) \\
        Numerical disagreements & 5 \\
        Decidability disagreements & 3 \\
        \bottomrule
    \end{tabular*}
\end{table}

\subsection{White-box Assessment}
\label{app:whitebox_dimensions}
The eight dimensions in Table~\ref{tab:whitebox_dimension_methods} use project-specific frozen checklists. Source inspection establishes implementation facts; native builds and recorded play establish observable behavior. A confirmed missing implementation or reproduced malfunction is a decidable failure. An unobserved precondition or unavailable view alone does not establish failure.

\begin{table*}[t]
    \centering
    \caption{White-box assessment criteria and primary evidence.}
    \label{tab:whitebox_dimension_methods}
    \scriptsize
    \setlength{\tabcolsep}{3pt}
    \renewcommand{\arraystretch}{1.1}
    \begin{tabular*}{\textwidth}{@{\extracolsep{\fill}}p{0.19\textwidth}p{0.75\textwidth}@{}}
    \toprule
    \textbf{Dimension} & \textbf{What is checked and on what evidence} \\
    \midrule
    Story completeness & Whether delivered narrative text or UI establishes the setting, player identity, objective and a coherent beginning and outcome; inspect the actual documents and in-game text. \\
    Mechanic completeness & Whether required mechanics are implemented, function under player inputs and produce their intended results. Inspect source, input/state traces and native result frames; assign the highest supported 10/50/100 level using frozen mechanism and atomic weights. \\
    Asset reservation & Whether placeholders map to traceable scene objects and stable replacement paths or interfaces, including relevant animation, VFX and audio hooks; inspect scene and construction code. This tests preparation for later replacement, not successful import during refinement. \\
    Reference consistency & Whether the rendered white-box expresses the referenced objects, approximate shapes/proportions, salient colors, landmarks and spatial arrangement; compare reference images with captured views, without demanding final textured assets. \\
    White-box quality & Whether the captured prototype shows the requisite scene and interaction objects legibly, with useful silhouettes and lighting and no conspicuous defects in observed views (e.g., missing surfaces, severe occlusion or broken camera). It does not certify unobserved viewpoints. \\
    Gameness & Whether UI layout is legible, controls and goals are communicated, and interactions produce the intended visible feedback. Apply the highest supported 10/50/100 level to every original check. Layout, guidance and feedback each receive one-third of the weight, with equal item weights within each group. \\
    Playability & Whether the delivered project builds, launches and its implemented mechanics operate without observed bugs under the executed tests; inspect native build output and recorded player inputs. This does not require all requested mechanics to exist and does not certify a complete game or full playthrough. \\
    Code quality & Whether actual source organization, naming/state flow, traceability and extension or asset-replacement boundaries support maintenance; inspect the delivered code. This is distinct from compilation and gameplay success. \\
    \bottomrule
    \end{tabular*}
\end{table*}

\paragraph{Why Playability can exceed Mechanic Completeness.}
\label{app:playability_scope}
Playability evaluates whether the build launches and the implemented mechanics operate without observed bugs under the executed tests, rather than whether all requested mechanics are present. Missing mechanics are assessed separately under Mechanic Completeness. A project may therefore launch and respond correctly to player inputs while omitting much of the requested gameplay. High Playability together with low Mechanic Completeness describes an operational but incomplete implementation; it does not certify a complete game.

\paragraph{White-box coverage.}
Table~\ref{tab:stage1_coverage} reports decidability coverage for the eight dimensions. A confirmed implementation gap or observed malfunction is covered; an unknown outcome is not. Coverage follows each dimension's criterion weights and game-level averaging, rather than pooling all checks across games. These percentages describe evidence coverage, not pass rates or independent judge reliability.

\begin{table*}[t]
    \centering
    \caption{White-box decidability coverage (\%). Explicit failures count as covered; UNKNOWN checks do not.}
    \label{tab:stage1_coverage}
    \scriptsize
    \setlength{\tabcolsep}{3pt}
    \renewcommand{\arraystretch}{1.1}
    \begin{tabular*}{\textwidth}{@{\extracolsep{\fill}}lcccccccc@{}}
    \toprule
    \textbf{Model} & \textbf{Story} & \textbf{Mechanic} & \textbf{Asset slots} & \textbf{Reference} & \textbf{White-box} & \textbf{Gameness} & \textbf{Playability} & \textbf{Code} \\
    \midrule
    Opus-5.5  & 90.38 & 67.71 & 87.18 & 59.38 & 41.01 & 80.07 & 66.67 & 97.44 \\
    Astra & 97.06 & 69.38 & 82.35 & 38.55 & 36.83 & 81.66 & 72.55 & 90.20 \\
    Sol-6.1   & 92.11 & 68.75 & 77.19 & 60.56 & 43.55 & 82.63 & 66.67 & 82.46 \\
    Kimi-K3  & 59.38 & 59.56 & 79.17 & 65.71 & 42.46 & 70.70 & 79.17 & 87.50 \\
    GLM-5.3   & 94.23 & 50.00 & 100.00 & 30.50 & 29.23 & 66.43 & 66.67 & 97.44 \\
    \bottomrule
    \end{tabular*}
\end{table*}

\subsection{Asset Fidelity and Intrinsic Quality}
\label{app:asset_metrics}
\paragraph{Consistency and reported metrics.}
Consistency averages rubric-based game match and reference-image similarity when a reference image is available; otherwise, it is assessed by game match alone using the task rubric. The result tables report modality-specific components: Fidelity in the main paper's 3D object and scene result tables denotes reference-image similarity, while Game in its motion result table denotes game match. The Fidelity columns report the reference-image similarity component alone.

\paragraph{Asset rubric coverage.}
Table~\ref{tab:asset_verification_coverage} reports rubric coverage for the 3D object, scene, audio, and video methods and settings listed below. Coverage concerns the applicable rubric checks supported by sufficient evidence for a definite assessment, rather than the fraction of tasks delivered. It describes evaluability, not asset quality; quality scores are reported in the main result tables.
\begin{table}[t]
    \centering
    \caption{Asset generation rubric coverage (\%).}
    \label{tab:asset_verification_coverage}
    \scriptsize
    \setlength{\tabcolsep}{3pt}
    \renewcommand{\arraystretch}{1.1}
    \begin{tabular*}{\columnwidth}{@{\extracolsep{\fill}}llc@{}}
    \toprule
    \textbf{Modality} & \textbf{Method / setting} & \textbf{Rubric coverage (\%)} \\
    \midrule
    3D object & Meshy & 88.59 \\
    3D object & Tripo & 89.66 \\
    \midrule
    3D scene & World Labs & 68.52 \\
    3D scene & HY-world-2.1~\cite{team2025hunyuanworld} & 68.63 \\
    3D scene & Opus-5.5 & 41.11 \\
    3D scene & Opus-5.5 + Meshy & 48.04 \\
    \midrule
    Audio & ElevenLabs SFX v2 & 100.00 \\
    Audio & Stable Audio 3 Large & 100.00 \\
    Audio & ElevenLabs Multilingual v2 & 100.00 \\
    Audio & MiniMax 2.8 HD & 100.00 \\
    \midrule
    Video & Seedance~\cite{gao2025seedance} (A) & 89.67 \\
    Video & Seedance (B) & 89.04 \\
    Video & MiniMax H3 (A) & 91.35 \\
    Video & MiniMax H3 (B) & 88.64 \\
    \bottomrule
    \end{tabular*}
\end{table}

\paragraph{Qwen-based reference fidelity.}
For 3D objects and scenes, Fidelity measures visual correspondence between the task reference image and multi-view renderings of the delivered asset. We use Qwen (\texttt{qwen3.7-plus}) as the visual judge. The judge receives the reference, labeled renderings and a fixed rubric, then rates four equally weighted aspects: subject identity, spatial layout and proportions, appearance and style, and distinctive details. Each aspect receives an integer from 0 to 4. Fidelity is normalized to a 0--100 scale:
\[
 F=25\,\frac{s_{\rm subject}+s_{\rm layout}+s_{\rm appearance}+s_{\rm details}}{4}.
\]
The judgment considers the supplied views jointly. Fidelity is distinct from textual requirement compliance and intrinsic quality; it measures visible reference correspondence rather than camera-registered 3D reconstruction accuracy. Missing references are marked not applicable and excluded from the Fidelity mean rather than scored as zero.

\paragraph{Object views.}
Each delivered object is rendered from 12 azimuths ($0^{\circ},30^{\circ},\ldots,330^{\circ}$) at elevation $15^{\circ}$, preserving its material appearance. Where needed, alpha is composited onto a controlled background. Qwen compares the reference with the multi-view evidence to assess the four aspects above.

\paragraph{Scene views.}
Delivered meshes or Gaussian splats are rendered in six external overviews and six horizontal ground-level views selected by a fixed support-surface/clearance rule. The evaluator loads the actual asset representation rather than using supplier thumbnails. Native 768$\times$768 renderings are reduced to at most 384$\times$384 per view and assembled into two labeled contact sheets. Qwen receives both sheets and the reference. Scores are averaged over the evaluated tasks within each method.

\paragraph{Scene quality.}
Intrinsic quality assesses the delivered scene independently of textual requirement compliance and reference fidelity. The main scene comparison reports rendered visual quality $V$. Mesh and texture-specification quality $G$ and the composite $Q_{\rm mesh}$ are reported separately in Table~\ref{tab:scene_quality_components}. A scene can therefore have high intrinsic quality while failing to depict the requested content or match its reference.

The visual component is the mean no-reference MUSIQ score over six fixed views:
\[
 V=\frac{1}{6}\sum_{i=1}^{6}\operatorname{MUSIQ}(I_i).
\]
For triangle-mesh scenes, the views are rendered from the front, back, left, right, top and three-quarter directions. The mesh and texture-specification component $G$ aggregates the pre-specified mesh diagnostics and texture-resolution match rate $m$. Here, $m$ is the proportion of referenced texture images whose width and height both match the task's specified texture size. The composite is defined as $Q_{\rm mesh}=0.5V+0.5G$. The detailed component values are reported in Table~\ref{tab:scene_quality_components} alongside the visual score.
Texture-resolution matching measures compliance with a texture specification rather than perceptual texture quality. The scene formula excludes target-face-count deviation because scene tasks do not consistently specify a target triangle count. These technical measurements complement the rendered-view score rather than establishing complete geometric, collision or navigational correctness.

For World Labs Gaussian scenes, $V$ is computed from six fixed projections of the supplied panorama. The accompanying collision GLB is not treated as the visible asset, and $G$ and $Q_{\rm mesh}$ are not applicable. Because the compared methods do not all expose a common visible triangle-mesh representation, the main table reports $V$ for every method, while $G$ and $Q_{\rm mesh}$ are provided as supplementary mesh-based diagnostics. Each scene requires six valid MUSIQ scores for $V$; the mesh composite additionally requires a valid $G$. Missing components are left unscored rather than filled with zero or assigned redistributed weights. Method-level results average the valid per-scene scores for the corresponding quantity.

\begin{table}[t]
    \centering
    \caption{Scene quality components. Columns report rendered visual quality $V$, mesh and texture-specification quality $G$, and the composite $Q_{\rm mesh}$. Each entry averages valid per-scene scores for that method; dashes denote inapplicable components.}
    \label{tab:scene_quality_components}
    \scriptsize
    \setlength{\tabcolsep}{3pt}
    \renewcommand{\arraystretch}{1.1}
    \begin{tabular*}{\columnwidth}{@{\extracolsep{\fill}}lccc@{}}
        \toprule
        \textbf{Method} & \textbf{Visual} & \textbf{Geometry} & \textbf{Composite} \\
        \midrule
        World Labs & 57.86 & -- & -- \\
        HY-world-2.1 & 67.73 & 58.81 & 63.27 \\
        Opus-5.5 & 64.63 & 75.96 & 70.30 \\
        Opus-5.5 + Meshy & 64.41 & 70.31 & 67.36 \\
        \bottomrule
    \end{tabular*}
\end{table}

\paragraph{Audio evaluation.}
Requirement compliance is assessed from the audible content. For speech, \texttt{qwen3-asr-flash} transcribes the audio without receiving the expected text; Sol-6.1 then compares the transcript with the original task text for semantic equivalence rather than exact spelling. Incoherent or contradictory content fails. This speech-content check does not assess tone, emotion, prosody, voice identity or speaker timbre. For sound effects, \texttt{qwen3.8-omni-flash} describes the audible events without receiving the target requirement, and Sol-6.1 compares the observation with that requirement. Content verdicts are binary: PASS receives 100 and FAIL receives 0. Unrecognized content receives 0; API errors remain unscored rather than being treated as recognition failures.

Audio Quality uses \emph{Production Quality} (PQ) from Meta Audiobox Aesthetics~\cite{tjandra2025meta}. VABench~\cite{hua2026vabench} also uses this evaluator; here, we report PQ alone rather than its four-axis aggregate. The original 1--10 PQ rating is mapped to a 0--100 scale:
\[
 Q_{\rm audio}=100\,\min\!\left(1,\max\!\left(0,\frac{\mathrm{PQ}-1}{9}\right)\right).
\]
Content Enjoyment (CE), Content Usefulness (CU) and Production Complexity (PC) are retained separately. They are not combined with PQ into a composite score. Signal-level diagnostics, such as loudness or clipping, are distinct from this perceptual quality measure.

\paragraph{CG video evaluation.}
Requirement compliance uses each task's frozen itemized rubric and chronological frame contact sheets. PASS and FAIL receive 1 and 0, respectively; PARTIAL receives 0.5 only where the original criterion permits partial credit. Checks with insufficient evidence remain undecidable: they are excluded from the conditional score but retained in the applicable-check denominator for coverage. Consistency assesses semantic continuity of characters and scenes within a video, separately from technical temporal stability. Quality is the equal-weight mean of spatial technical quality and temporal technical quality, both on a 0--100 scale:
\[
 Q_{\rm video}=\frac{S_{\rm spatial}+T_{\rm temporal}}{2}.
\]
For spatial quality, a video of duration $D$ is divided into 16 equal time intervals. One frame is extracted at each midpoint, $t_i=D(i+0.5)/16$ for $i=0,\ldots,15$, with timestamps rounded to milliseconds and the decoded spatial resolution preserved. Let $\bar B$ and $\bar N$ be the mean raw BRISQUE and NIQE values over all 16 frames. Each lower-is-better mean is converted to a higher-is-better index before the two indices are averaged:
\[
\begin{aligned}
 b&=\frac{100}{1+\max(\bar B,0)/50},\qquad
 n=\frac{100}{1+\max(\bar N,0)/5},\\
 S_{\rm spatial}&=\frac{b+n}{2}.
\end{aligned}
\]
The constants 50 and 5 are fixed protocol parameters at which the respective transformed index equals 50; they are not official metric bounds or human-calibrated thresholds. MUSIQ is retained only as an auxiliary diagnostic and does not enter $S_{\rm spatial}$ or $Q_{\rm video}$. A missing or invalid measurement among the fixed samples leaves the corresponding metric unscored, rather than averaging a selected subset or redistributing its weight.

Temporal quality uses all decoded frames at their original temporal sampling, with spatial dimensions reduced proportionally only when the longer side exceeds 512 pixels. Farneb\"ack forward and backward optical flow align adjacent frames. For each pair $j$, $e_j$ is the mean absolute motion-compensated RGB residual and $\ell_j$ is the mean signed motion-compensated grayscale residual, with pixel values normalized to 0--1. Residuals use pixels passing the forward--backward flow-consistency test; when fewer than 25\% of pixels qualify, the implementation falls back to in-bounds pixels, or to unwarped full-frame residuals if those also cover less than 25\%. For a video with $L\geq3$ frames,
\[
 E=\frac{1}{L-1}\sum_{j=1}^{L-1}e_j,\qquad
 F=\frac{1}{L-2}\sum_{j=1}^{L-2}|\ell_{j+1}-\ell_j|.
\]
The temporal score averages the transformed alignment-error and brightness-residual-change indices:
\[
 T_{\rm temporal}=\frac12\left[
 \frac{100}{1+E/0.05}+\frac{100}{1+F/0.02}\right].
\]
The scales 0.05 and 0.02 are fixed protocol parameters. All adjacent pairs and triples contribute, including suspected shot transitions. Thus, spatial quality uses the 16 sampled frames, whereas temporal quality uses the full decoded sequence. These temporal measurements assess local technical stability, separately from action correctness and the rubric judgments of requirement compliance and semantic consistency.

\paragraph{Human motion.}
Motion is assessed along three independent 1--5 axes. Requirement match checks compliance with the frozen motion task, including applicable constraints on action phases, limbs, direction, duration and looping. Game match evaluates rhythm, amplitude, style and readability of key poses relative to the gameplay, character and scene context. Naturalness and plausibility assesses the visible motion on the proxy skeleton, including obvious distortions, contact errors or foot sliding. The comparison covers 275 humanoid motions from 43 games, drawn from 292 requested tasks. The other 17 mechanical, vehicle and prop tasks fall outside the humanoid protocol and are not scored as zeros.

Each axis uses the same five anchors: 1, clearly unmet; 2, major deficiencies; 3, basically satisfied with visible defects; 4, good with only minor issues; and 5, strongly satisfied without obvious issues. Each numerical rating requires a brief reason and references to the visual evidence actually inspected; file existence or a generation plan alone does not establish success.

Dedicated motion-evaluation scripts load the exported motions and assemble frozen task/context metadata and views of a neutral-adult, 55-joint SMPL-X proxy at 12 evenly spaced time points, including endpoints, from frontal and side views. The generation agents support motion generation and skeletal preparation, including rigging and retargeting; the three-axis assessment is performed through the separate evaluation pipeline. Each axis averages only its scored cases, with missing evidence reported separately; the axes are not combined. 

\subsection{Refinement Coverage}
\label{app:refine_coverage}
Table~\ref{tab:stage3_refine_coverage} reports coverage for the four dimensions in the main paper's refinement results. These are decidability percentages, not success rates. Inapplicable categories are excluded rather than marked UNKNOWN. VFX is assessed within relevant game-feel checks, not as a fifth aggregate column.

\begin{table}[t]
    \centering
    \caption{Refinement coverage (\%). Coverage measures the proportion of applicable checks with definite verdicts, including both passes and failures.}
    \label{tab:stage3_refine_coverage}
    \scriptsize
    \setlength{\tabcolsep}{3pt}
    \renewcommand{\arraystretch}{1.1}
    \begin{tabular*}{\columnwidth}{@{\extracolsep{\fill}}lcccc@{}}
    \toprule
    \textbf{Model} & \textbf{Debugging} & \textbf{Game-feel} & \textbf{Asset import} & \textbf{Texturing} \\
    \midrule
    Opus-5.5  & 99.09 & 97.42 & 92.87 & 97.22 \\
    Astra & 90.00 & 90.28 & 81.35 & 81.67 \\
    Sol-6.1   & 89.24 & 81.94 & 86.36 & 83.89 \\
    Kimi-K3  & 92.23 & 94.40 & 88.84 & 77.22 \\
    GLM-5.3   & 75.71 & 78.77 & 71.58 & 72.22 \\
    \bottomrule
    \end{tabular*}
\end{table}

\subsection{Additional Modality-Wise Import Analysis}
\label{app:modality_import}

To complement the 3D object import evaluation in the main paper, we additionally evaluate the import of 3D scenes, audio, motion, and CG video. For each task, all agents receive the same asset inputs and integration requirements. Table~\ref{tab:modality_import_requirements} summarizes the modality-specific evaluation criteria. Table~\ref{tab:stage3_modality_import} reports Import scores, and Table~\ref{tab:stage3_modality_import_coverage} reports coverage.

\begin{table}[t]
    \centering
    \caption{Modality-specific Import evaluation criteria.
    Asset identity and trigger timing are assessed against
    each asset's task specification using evidence from
    the running game.}
    \label{tab:modality_import_requirements}
    \footnotesize
    \setlength{\tabcolsep}{3pt}
    \renewcommand{\arraystretch}{1.15}
    \begin{tabular}{@{}p{0.16\columnwidth}p{0.79\columnwidth}@{}}
        \toprule
        \textbf{Modality} & \textbf{Evaluation criteria} \\
        \midrule
        3D scene &
        In-game images show that an identifiable part of
        the supplied scene is incorporated into the
        running game's environment. \\
        \addlinespace
        Audio &
        Playback events identify the specified audio asset
        and show that it is triggered at the required time,
        supported by recorded audio output. \\
        \addlinespace
        Motion &
        The specified motion is triggered at the required
        time and applied to the in-game character.
        Native gameplay frames show the motion without
        evident deformation. \\
        \addlinespace
        CG video &
        Playback events identify the specified video asset
        and its trigger timing. Visual assessment uses the
        first observed playback frame and the last frame
        before natural completion; only the first frame
        is required for a verified intentional skip. \\
        \bottomrule
    \end{tabular}
\end{table}

\begin{table}[t]
    \centering
    \caption{Additional modality-wise Import scores (\%) on the selected 13-task cohort. Best score in each modality is shown in \textbf{bold}.}
    \label{tab:stage3_modality_import}
    \scriptsize
    \setlength{\tabcolsep}{3pt}
    \renewcommand{\arraystretch}{1.12}
    \begin{tabular*}{\columnwidth}{@{\extracolsep{\fill}}lcccc@{}}
    \toprule
    \textbf{Model} & \textbf{3D scene} & \textbf{Audio} & \textbf{Motion} & \textbf{CG video} \\
    \midrule
    Opus-5.5 & \textbf{93.06} & \textbf{54.58} & \textbf{45.14} & \textbf{74.44} \\
    Astra    & 88.33  & 54.17 & 35.30  & 65.56 \\
    Sol-6.1  & 69.72 & 51.58 & 32.78 & 62.47 \\
    Kimi-K3  & 51.43  & 42.86 & 30.24  & 51.43 \\
    GLM-5.3  & 55.56 & 47.08 & 34.73 & 58.33 \\
    \bottomrule
    \end{tabular*}
\end{table}

\begin{table}[t]
    \centering
    \caption{Modality-wise Import coverage (\%) on the same 13-task cohort. Coverage measures checks with known verdicts relative to all applicable checks, averaged over games.}
    \label{tab:stage3_modality_import_coverage}
    \scriptsize
    \setlength{\tabcolsep}{3pt}
    \renewcommand{\arraystretch}{1.12}
    \begin{tabular*}{\columnwidth}{@{\extracolsep{\fill}}lcccc@{}}
    \toprule
    \textbf{Model} & \textbf{3D scene} & \textbf{Audio} & \textbf{Motion} & \textbf{CG video} \\
    \midrule
    Opus-5.5 & 91.67 & 95.83 & 72.73 & 93.06 \\
    Astra    & 82.50 & 83.33 & 72.50 & 88.89 \\
    Sol-6.1  & 72.73 & 95.45 & 79.17 & 81.82 \\
    Kimi-K3  & 85.71 & 44.44 & 67.74 & 42.86 \\
    GLM-5.3  & 86.11 & 83.33 & 51.84 & 95.83 \\
    \bottomrule
    \end{tabular*}
\end{table}

\paragraph{Refinement findings.}
The additional modality-wise results extend the main paper’s finding beyond 3D object import: current agents demonstrate multimodal asset-import capabilities, while correctly configuring the imported assets and connecting them to the intended gameplay remains challenging. Opus-5.5 achieves the highest scores across all four additional modalities, whereas the performance of the other configurations varies by modality. Together, these results reinforce the importance of project-aware configuration, asset binding, and runtime verification during refinement.

\subsection{A Worked Evaluation Example}
\label{app:worked_evaluation}
We trace one saved refinement check from its task requirement to its final credit, using Astra's Unity refinement of G015 (Garden Revival). The same check appears in Figure~\ref{fig:stage3_rubric_runtime_examples}(a). The descriptions below translate and abridge the saved task, plan and judgment while retaining their identifiers and observations.

\paragraph{Task requirement and frozen check.}
The refinement task requires the exploration HUD to update the current objective. Check \texttt{G015.GF.0053.simple\_v1} tests this by completing an exploration goal that advances the stage and checking that the HUD names the actual next objective. Its frozen standard requires a HUD view before completion and another after completion, with the completion event where needed. Basic counterexamples include a stale objective, an incorrect or skipped next objective, and an absent objective. Thus, showing an objective label alone does not satisfy the check; its content must follow the gameplay transition.

\paragraph{Source inspection and planned interaction.}
The saved source judgment cites the state-dependent objective selection in \texttt{GardenGame.cs} and its display in \texttt{GardenUI.cs}. The planner then constructs a normal-input route to the dash ability node. In the saved \texttt{unlock\_and\_use\_dash} probe, the player returns toward the node using A for 1000\,ms, interacts using E for 60\,ms, and leaves 1400\,ms for the acquisition presentation and subsequent HUD to become visible. The plan also includes later traversal probes that exercise objective changes. These durations specify this project's test procedure; the observations recorded during execution determine whether the check is met.

\paragraph{Recorded evidence.}
Table~\ref{tab:worked_g015_evidence} lists the cited observations from take 1. Frames 62 and 67 establish the before/after objective change around acquisition; frame 63 supplies the intervening acquisition cue. Frames 85 and 86 provide a further transition when the fissure is crossed. The evidence therefore links the displayed instruction to observed progress rather than to the planner's expected observations.

\begin{table}[t]
    \centering
    \caption{Saved runtime evidence for the G015 HUD-update check. Frame numbers refer to take 1. Figure~\ref{fig:stage3_rubric_runtime_examples}(a) shows the acquisition transition.}
    \label{tab:worked_g015_evidence}
    \small
    \setlength{\tabcolsep}{4pt}
    \renewcommand{\arraystretch}{1.12}
    \begin{tabular}{@{}p{0.12\columnwidth}p{0.81\columnwidth}@{}}
        \toprule
        \textbf{Frame} & \textbf{Recorded observation} \\
        \midrule
        62 & HUD: ``Find the DASH pod in Flowerbeds''; abilities remain locked. \\
        63 & Acquisition presentation: ``MODULE SYNCHRONIZED: DASH''. \\
        67 & Exploration HUD: ``Cross the 4 m fissure with SHIFT''; DASH is owned. \\
        85 & The HUD still requests the fissure crossing before completion. \\
        86 & The player dashes across the fissure; the next objective becomes ``Find the DOUBLE JUMP pod in Hanging Vines''. \\
        \bottomrule
    \end{tabular}
\end{table}

\paragraph{Judgment and credit.}
The saved verdict marks \texttt{source\_existence} as \texttt{EXISTS}, \texttt{basic\_function} as \texttt{NORMAL}, and \texttt{result\_outcome} as \texttt{ACHIEVED}. It identifies \texttt{FRAME:T1:00067} as the result frame and cites the surrounding frames as context. The recorded score assigns this check a credit of 1.0. This is a check-level result for objective guidance; it does not establish that the entire game or every requested mechanic is complete.

\subsection{Evaluation Prompts and Structured Outputs}
\label{app:eval_prompts}
The following excerpts document the actual planner and judge calls for the worked refinement example. They show the constraints and selected output fields; project-specific context, other checks and auxiliary fields are omitted for space. English prompt excerpts are reproduced from the saved calls, while the refinement scoring instructions are summarized in English. These excerpts describe refinement evaluation; the white-box Mechanic Completeness and Gameness protocols retain their own frozen checks.

\paragraph{Planner instructions.}
The planner receives the supplied project, task requirements, target checks, engine entry and recording budget. The saved invocation instructs it:
\begin{quote}
\small
Read the project source and input/requirement.txt (read-only). Return ONE plan that tries to observe as many TARGETS below as the game actually allows, using only normal player input.

Rules: never call game functions, edit state, or invent controls; use only inputs the code really reads.

A partial plan is acceptable --- leave a target out rather than fabricate a way to reach it.

Each probe lists the criterion\_ids it is meant to make observable.
\end{quote}
For this Unity take, the call specifies a 300000\,ms gameplay budget, an initial recorder wait of 1800\,ms, and timed native input or mouse steps with empty watchers. Each step includes a purpose and expected observation. A selected fragment of the returned plan is:
\begin{quote}
\footnotesize
\begin{verbatim}
{
  "engine": "unity3d",
  "max_duration_ms": 300000,
  "probes": [{
    "id": "unlock_and_use_dash",
    "criterion_ids": [
      "G015.GF.0053.simple_v1"
    ],
    "steps": [{
      "id": "unlock_dash",
      "kind": "input",
      "key": "e",
      "duration_ms": 60
    }]
  }]
}
\end{verbatim}
\end{quote}
The full saved probe also targets a dash-mechanic check and includes approach, presentation and dash steps. The fragment retains only the HUD-check identifier and interaction step to illustrate the field structure.

\paragraph{Judge instructions.}
The judge receives the frozen checks and standards, source/document evidence, recorded runtime channels and indexed visual evidence. Its saved invocation explicitly separates observations from expectations:
\begin{quote}
\small
Do not infer a frame observation from captions or action expectations. If the attachments cannot be seen, report HARNESS\_ERROR.

REQUIREMENTS is context only, never proof. DOC: files are declarations; implementation needs SRC:.

Tiered checks: fill source\_existence / basic\_function / result\_outcome independently; claim only what the cited evidence shows; exact timings, distances and numbers are diagnostics, not gates.
\end{quote}
The refinement instructions assign the highest supported level: 0.1 for a source implementation connected to gameplay, 0.5 for observed basic functionality on the correct target without a known basic bug, and 1 for the demonstrated intended outcome. An observed wrong result or basic bug requires a counterexample. Insufficient evidence must not be converted into an invented observation. Citations use evidence identifiers with 1-based line numbers for text and line 0 for images. The following selected fields reproduce the saved HUD-check verdict:
\begin{quote}
\footnotesize
\begin{verbatim}
"G015.GF.0053.simple_v1": {
  "source_existence": {
    "status": "EXISTS"
  },
  "basic_function": {
    "status": "NORMAL"
  },
  "result_outcome": {
    "status": "ACHIEVED",
    "result_frame_id":
      "FRAME:T1:00067",
    "frame_assessment":
      "clear_intended_result"
  }
}
\end{verbatim}
\end{quote}
The complete verdict additionally records evidence observations, source line references, reasons, counterexamples where applicable and validation fields. The evaluation code checks evidence references against the supplied packet before calculating credit. Unsupported citations withdraw the affected level; the resulting valid verdict is then scored using the separate aggregation and coverage rules in Section~\ref{app:aggregation}.

\subsection{Rubric-Grounded Runtime Examples}
\label{app:runtime_examples}
\begin{figure*}[t]
    \centering
    \includegraphics[width=\textwidth,height=0.80\textheight,keepaspectratio]{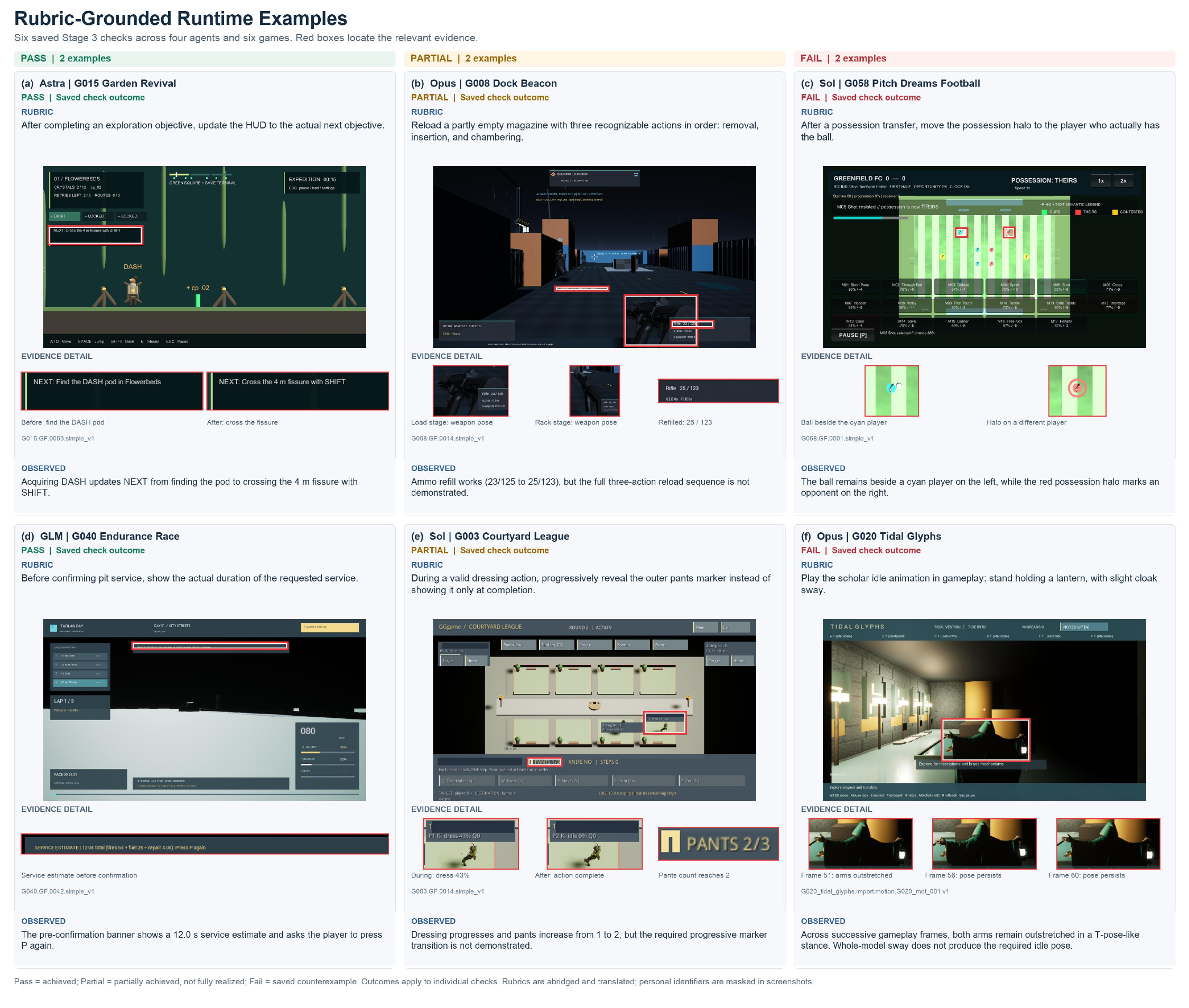}
    \caption{Rubric-grounded refinement runtime examples. Pass: (a) the HUD updates to the next objective and (d) the service duration is shown before confirmation. Partial (partially achieved, not fully realized): (b) ammunition refill works, but the full three-action reload sequence is not demonstrated; (e) dressing and the pants-count update work, but the required progressive marker transition is not demonstrated. Fail: (c) the possession halo marks a player other than the ball carrier and (f) the scholar retains a T-pose-like stance during the required idle animation. Labels follow saved check-level credits of 1, 0.5 and 0. Red boxes locate relevant evidence; detail panels show crops or successive frames. Rubric text is abridged and translated, and personal identifiers are masked.}
    \label{fig:stage3_rubric_runtime_examples}
\end{figure*}

Figure~\ref{fig:stage3_rubric_runtime_examples} pairs six refinement checks with their rubric requirements and recorded runtime evidence across four agents and six games. The saved outcomes comprise two passes, two partial results and two failures. These outcomes refer to individual checks: a partial result denotes partial fulfillment of the requirement, with a credit of 0.5, rather than full realization. The examples cover objective guidance, service estimates, reload feedback, dressing feedback, possession indicators and motion integration.

\paragraph{Evaluation procedure.}
Each delivered project is evaluated in an isolated copy against the task requirements, reference materials and frozen rubric. Source inspection locates the relevant implementation, scene and native entry points. The planner maps rubric items to executable tests, specifying their preconditions, player inputs and expected observations. Engine adapters launch the project and execute the planned inputs through the running game, retaining rendered frames and available game-state, event and runtime logs. Evidence is linked to the corresponding check identifiers; temporal requirements are assessed using successive frames rather than a single still image. Sol 6.1 judges these materials against each frozen requirement and returns a structured verdict with supporting evidence references.

\paragraph{Check-level scoring.}
The highest supported level is retained: 0.1 for an implemented and connected source path, 0.5 for observed basic functionality on the correct target without a known basic bug, and 1 for a demonstrated intended result. A confirmed missing implementation or reproduced basic bug receives 0; checks without a valid, decidable judgment remain UNKNOWN. In Figure~\ref{fig:stage3_rubric_runtime_examples}, both partial examples receive 0.5: ammunition refill or dressing works, while the complete requested presentation is not demonstrated. Dimension scores and coverage are then computed separately using the aggregation rules above.

\subsection{Observed Asset-Integration Failures}
\label{app:integration_failures}
\paragraph{Scope and evidence.}
The refinement study covers 13 large-tier Unity and Unreal Engine tasks across five models. Saved project diagnostics and engine captures provide qualitative examples of asset integration problems. Import-presence checks and visual inspection address different aspects of integration: finding an asset in a project does not establish correct placeholder replacement, skeleton binding or material rendering. Visual captures show the observed appearance, while identifying the underlying cause may require additional inspection.

\begin{figure*}[t]
    \centering
    \includegraphics[width=\textwidth]{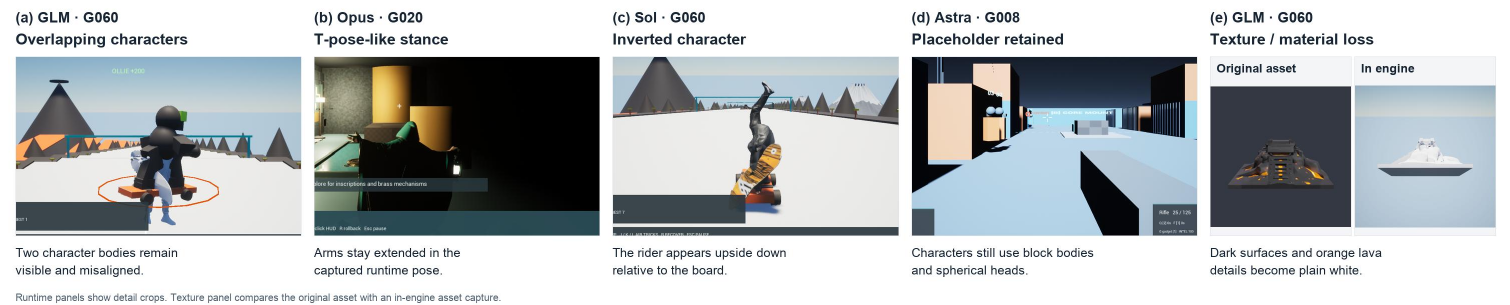}
    \caption{Qualitative refinement integration anomalies. (a) GLM, G060: overlapping and misaligned character bodies. (b) Opus, G020: a T-pose-like stance. (c) Sol, G060: an inverted rider. (d) Astra, G008: retained primitive placeholder geometry. (e) GLM, G060: missing textures and materials. Panels (a)--(d) show crops of recorded runtime frames; panel (e) compares the original asset with its in-engine capture.}
    \label{fig:stage3_integration_failures}
\end{figure*}

\paragraph{Qualitative examples.}
Figure~\ref{fig:stage3_integration_failures} presents five examples from four models, showing overlapping or misaligned bodies, T-pose-like stances, inverted riders, retained primitive placeholders, and missing textures or materials. Multiple visible issues may occur in the same game.

\end{document}